%% file: main.tex
\documentclass[10pt,twocolumn,letterpaper]{article}

\usepackage{cvpr}              
\usepackage{booktabs,multirow}
\input{preamble}
\definecolor{cvprblue}{rgb}{0.21,0.49,0.74}
\usepackage[pagebackref,breaklinks,colorlinks,allcolors=cvprblue]{hyperref}

\makeatletter
\g@addto@macro\@maketitle{%
  \begin{minipage}{\textwidth}
    \centering
    \includegraphics[width=\textwidth]{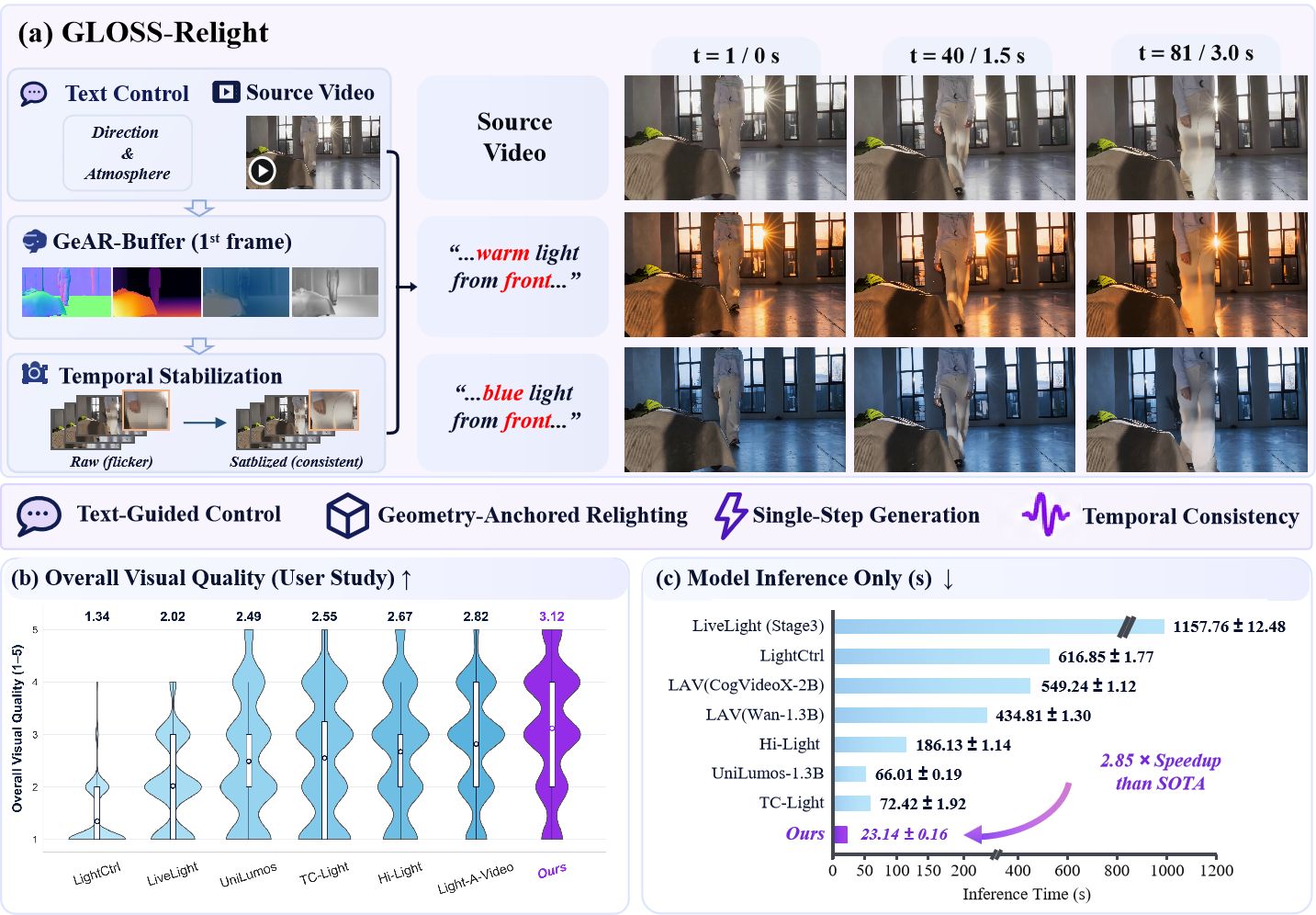}
    \captionsetup{hypcap=false}
    \captionof{figure}{\textbf{Overview and evaluation of GLOSS-Relight.} (a) The proposed framework and representative text-guided relighting results.\ (b) GLOSS-Relight receives the highest mean rating for overall visual quality in the user study.\ (c) GLOSS-Relight has the lowest model inference time among the evaluated methods on 81-frame clips.}
    \label{fig:overall}
  \end{minipage}%
  \par\vspace{12pt}%
}
\makeatother

\def\confName{CVPR}
\def\confYear{2027}

\title{GLOSS-Relight: Geometry-Anchored Lighting Conditioning for One-Step Video Relighting with Source-Guided Temporal Stabilization}

\author{
Runqi Meng$^{1}$,
Zonghao Lin$^{1}$,
Anqi Tang$^{2}$,
Ziyang Zong$^{1,3}$,
An Yan$^{1}$,\\
Yingfang Zhu$^{1}$,
Fengjie Zhu$^{1}$,
Leilei Cao$^{1,\dagger}$\\
{ $^{1}$Transsion,
$^{2}$University of Electronic Science and Technology of China},\\
{ $^{3}$Sun Yat-sen University},\\
{ $^{\dagger}$Corresponding author},\\
{Project page: \href{https://runqimeng.github.io/GLOSS-Relight-HomePage/}{GLOSS-Relight}}
}

\begin{document}
\maketitle
\input{sec/0_abstract}    
\input{1_intro}

\input{sec/2_relatedwork}
\input{sec/3_Method}

\input{sec/4_Experiments}

\input{sec/5_discussion}

\subsection*{LLM Usage Statement}
We used ChatGPT to assist with literature review, manuscript editing, and code implementation. The authors made the final decisions on the research direction, theoretical development, experimental design, and data selection. The authors reviewed all AI-assisted material incorporated into the work and take full responsibility for its content.
{
    \small
    \bibliographystyle{ieeenat_fullname}
    \bibliography{main}
}

\input{sec/X_suppl.tex}


\end{document}

%% file: sec/0_abstract.tex
\begin{abstract}
Video relighting modifies scene illumination while preserving the content and motion of the source video.
Text provides an intuitive way to specify lighting direction and atmosphere, yet achieving spatially accurate illumination changes and temporal consistency under scene motion remains challenging.
We present GLOSS-Relight, a text-guided framework that integrates geometry-anchored lighting conditioning, one-step generation, and source-guided temporal stabilization.
Specifically, we propose a Geometry-Anchored Relative Lighting Buffer (GeAR-Buffer) that combines first-frame geometry with text-specified lighting parameters to encode source-relative illumination changes and directional surface responses.
Conditioned on the GeAR-Buffer, our one-step relighting model then predicts the relit latent directly from the source latent in a single diffusion transformer evaluation.
Finally, source-guided temporal stabilization exploits optical flow from the source video to align neighboring relit frames, suppress residual flicker, and selectively restore high-resolution details.
We evaluate GLOSS-Relight on two benchmarks.
On the 300-case paired benchmark, GLOSS-Relight improves PSNR
by 5.96~dB and reduces LPIPS by 47.1\% relative to the strongest
evaluated baseline on both metrics, using lighting recipes fitted
to the first reference frame.
On 120 unpaired DAVIS cases, qualitative results demonstrate
control over lighting direction and atmosphere using only the
source video and a text prompt.
For 81-frame clips, GLOSS-Relight achieves a $2.85\times$ speedup
in model inference over the fastest evaluated baseline.

\end{abstract}

%% file: 1_intro.tex
\section{Introduction}
\label{sec:intro}

Video relighting aims to modify the illumination of captured videos according to user-specified lighting conditions while preserving scene content and motion, with applications ranging from film post-production to Live Photo editing. Unlike single-image relighting, video relighting must account for changes in surface orientation and visibility as the scene evolves. Jointly processing many frames can be computationally expensive, whereas relighting frames independently can introduce flicker and inconsistent shading. Consequently, achieving fine-grained lighting control and temporal coherence while preserving visual fidelity at low inference cost remains a central challenge.

Specifically, the core difficulty in fine-grained video relighting lies in jointly addressing three interrelated requirements: (1) spatial lighting control, (2) temporal coherence, and (3) inference efficiency. Spatial lighting control requires translating target lighting specifications into scene-dependent illumination, whose spatial distribution is governed by surface orientation, geometry, and visibility. Temporal coherence requires the relit appearance to respond to scene motion while avoiding unintended frame-to-frame fluctuations. Inference efficiency demands limiting the computational cost of constructing time-varying lighting conditions and synthesizing the relit video. These requirements are closely coupled: scene motion alters surface orientations and visibility, requiring corresponding adjustments in spatial illumination, while reconstructing geometry-aware lighting conditions across frames and performing iterative video generation can substantially increase inference cost.

Recent video relighting methods have explored two main paradigms to tackle these challenges: training-free and training-based approaches. Training-free methods extend pretrained image relighting priors to videos through cross-frame feature interactions~\cite{light_a_video}, inference-time temporal refinement~\cite{tc_light,hi_light}, or explicit light-trajectory guidance~\cite{lightctrl}. While effective, these approaches primarily rely on inference-time coordination or pretrained video priors to maintain temporal coherence, rather than explicitly learning motion-dependent lighting representations. By contrast, training-based methods learn video-level relighting with structured geometric and illumination guidance. UniLumos~\cite{unilumos} incorporates geometry-aware feedback, while LiveLight~\cite{livelight} employs depth-aware irradiance conditioning for efficient streaming generation. Meanwhile, V-RGBX~\cite{vrgbx} and Relit-LiVE~\cite{relit_live} explore intrinsic-aware editing and environment-based lighting representations, respectively. Despite these advances, balancing fine-grained lighting control, temporal coherence, and inference efficiency remains challenging.


To address these challenges, we propose \textbf{GLOSS-Relight}, a text-guided video relighting framework
that integrates \textbf{G}eometry-Anchored \textbf{L}ighting Conditioning for
\textbf{O}ne-Step Video Relighting with \textbf{S}ource-Guided Temporal
\textbf{S}tabilization.
As shown in Fig.~\ref{fig:overall}, given a source video and a textual
lighting instruction, we first construct a Geometry-Anchored Relative
Lighting Buffer (\textbf{GeAR-Buffer}) from first-frame geometry and a
lighting recipe derived from the instruction. The buffer encodes spatially
varying illumination changes relative to the source.
Next, conditioned on the GeAR-Buffer, our one-step relighting model
predicts the relit latent directly from the source latent in a single
diffusion transformer evaluation.
Finally, Source-Guided Temporal Stabilization refines the decoded video
using motion and texture cues from the source video.

To provide paired supervision for text-guided video relighting, we construct
a training dataset of approximately 10,000 source--target video pairs with
lighting instructions. We generate a relit keyframe for each source clip
and instruction, propagate the edit through the clip, and screen the
resulting pairs. We also construct two complementary benchmarks.
The paired benchmark contains 300 cases with relit references and evaluates
reconstruction fidelity under lighting recipes fitted to the first reference
frame. The unpaired benchmark uses 120 DAVIS cases to qualitatively
evaluate text-guided lighting control on real-world videos.

Our main contributions are summarized as follows:
\begin{itemize}
    \item \textbf{Source-Anchored One-Step Video Relighting.}
    We introduce GLOSS-Relight, which encodes source-relative illumination
    changes in a GeAR-Buffer anchored to first-frame geometry, conditions
    one-step prediction of the relit latent from the source latent on this
    buffer, and refines the decoded video through source-guided temporal
    fusion and edge-consistent detail restoration.

    \item \textbf{Paired Training Data and Evaluation Benchmarks.}
    We construct a paired video relighting dataset with textual lighting
    instructions and two complementary evaluation benchmarks.
    We will publicly release all three resources.

    \item \textbf{Relighting Fidelity and Text-Guided Control.}
With reference-fitted recipes, GLOSS-Relight ranks first in PSNR and LPIPS
among evaluated methods on 300 paired cases. Qualitative results on 120
unpaired DAVIS cases show text-guided control of lighting direction and
atmosphere.
\end{itemize}

%% file: sec/2_relatedwork.tex
\section{Related Work}
\label{sec:RelatedWork}

\subsection{Diffusion-Based Video Relighting}

Diffusion-based image relighting has established powerful illumination editing priors, as demonstrated by IC-Light~\cite{ic_light}. Extending these capabilities to videos, however, requires maintaining consistent illumination and appearance across frames. Training-free approaches address this issue by incorporating temporal constraints into pretrained diffusion models. Light-A-Video~\cite{light_a_video} combines cross-frame light attention with progressive light fusion, while TC-Light~\cite{tc_light} employs two-stage post-optimization to align global exposure and fine-grained appearance. Hi-Light~\cite{hi_light} further explores motion-adaptive filtering and detail preservation, whereas LightCtrl~\cite{lightctrl} introduces explicit light-trajectory guidance through pretrained image and video diffusion priors. In contrast, training-based approaches learn video-level relighting through task-specific adaptation. RelightVid~\cite{relightvid} trains a temporally consistent relighting model using augmented and rendered video data. UniLumos~\cite{unilumos} incorporates geometry-aware feedback into a flow-matching framework, while LiveLight~\cite{livelight} combines structured lighting conditions with few-step streaming generation. More recently, HorizonRelight~\cite{horizonrelight} propagates target-domain latent context across video windows to improve long-horizon consistency. Unlike approaches that primarily enforce temporal consistency through output refinement or generative context propagation, our method explicitly predicts motion-conditioned RGB lighting guidance from a geometry-grounded first-frame anchor to condition source-preserving, single-forward video relighting.

Related work on general text-driven video editing also addresses temporal consistency through inter-frame propagation or diffusion-feature correspondence, as in StableVideo and TokenFlow~\cite{stablevideo,tokenflow}. These methods target semantic video editing rather than lighting-specific control.

\subsection{Geometry-Aware Relighting}

Beyond temporal consistency, realistic relighting requires
modeling the interaction between illumination, scene geometry,
and surface properties. Existing approaches incorporate
geometric and physical priors at different levels.
LightIt~\cite{lightit} conditions diffusion-based relighting
on surface normals and shading, while SwitchLight~\cite{switchlight} employs physics-guided intrinsic
decomposition to separate reflectance from illumination.
More explicit scene representations are explored by
DiffusionRenderer~\cite{diffusionrenderer}, which connects
inverse and forward rendering through geometry and material
estimation, and V-RGBX~\cite{vrgbx}, which models intrinsic
properties to support video editing and keyframe propagation.
Alternatively, Relit-LiVE~\cite{relit_live} incorporates
view-aligned environment lighting and reference appearance
for video relighting. While these methods demonstrate the
benefits of structured scene representations, their
effectiveness can depend on the accuracy of estimated
geometry and intrinsic properties.

\subsection{Controllable Lighting Editing}

While geometry-aware modeling establishes how illumination relates to scene structure, controllable relighting additionally requires specifying the desired lighting transformation. Existing methods differ in the granularity and representation of their control signals. Text2Relight~\cite{text2relight} explores semantic lighting manipulation through natural-language descriptions, offering flexible high-level editing. For more explicit control over illumination, LightCtrl~\cite{lightctrl} introduces light-map injection to guide user-defined lighting trajectories in videos. Structured lighting specifications provide another form of control:
UniLumos~\cite{unilumos} guides generation with annotated lighting attributes, while LiveLight~\cite{livelight} enables interactive point-light control through multi-plane irradiance conditioning.


%% file: sec/3_Method.tex
\section{Method}
\label{sec:Method}

\begin{figure*}[t]
    \centering
    \includegraphics[width=\textwidth]{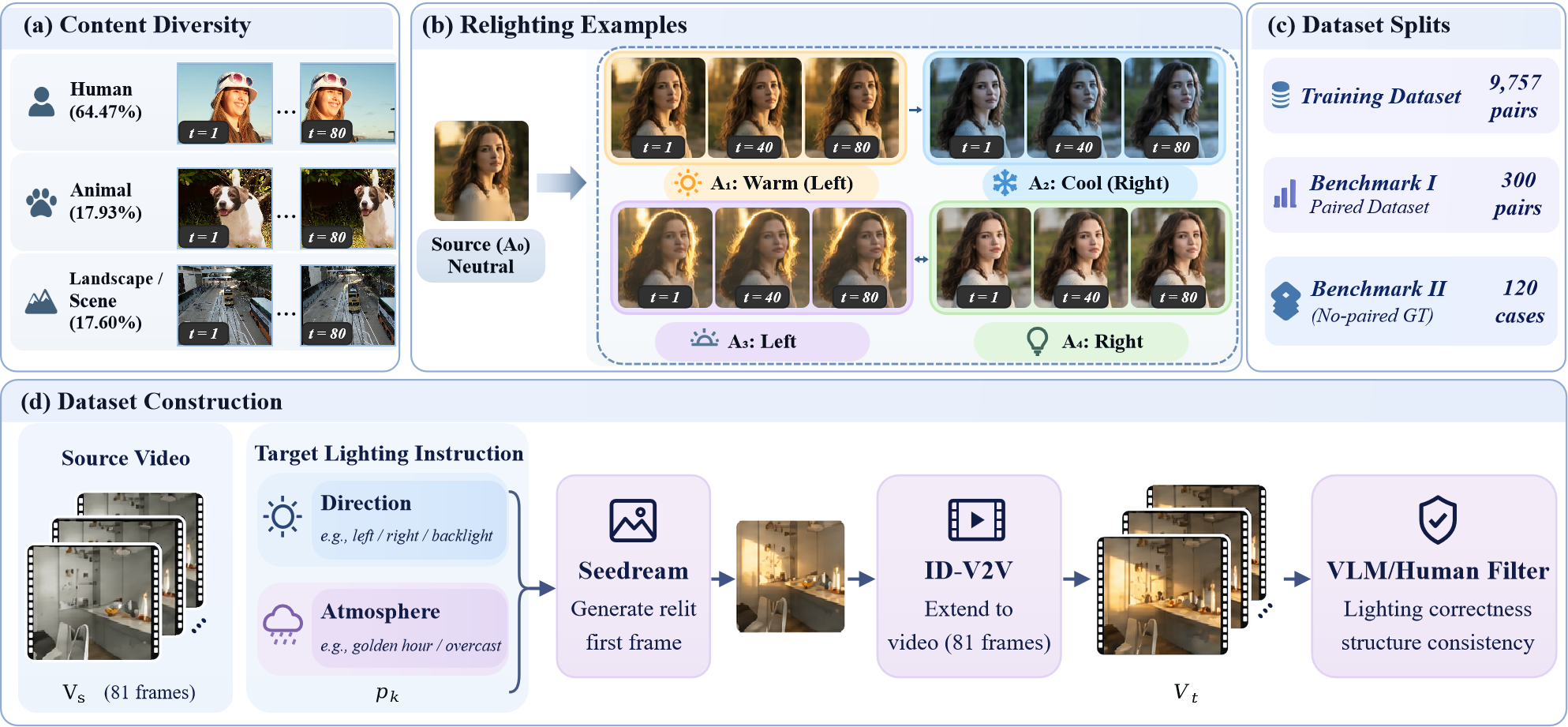}
    \caption{Dataset construction and statistics.\ (a) Content diversity across human, animal, and landscape scenes.\ (b) Examples of multiple directional and atmospheric lighting conditions applied to the same source video.\ (c) Training dataset statistics and two complementary evaluation benchmarks.\ (d) Our data construction pipeline, which generates relit keyframes using Seedream, propagates them into videos using ID-V2V, and applies VLM-based and human quality filtering.}
    \label{fig:dataset}
\end{figure*}

Given a source video $V_s=\lbrace I_t^s\rbrace_{t=0}^{T-1}$
and a textual lighting instruction $p$, our goal is to
generate a relit video $\hat V$ that follows the
specified illumination while preserving scene content
and motion. We develop \textbf{GLOSS-Relight} based on
the pretrained Wan2.1-T2V-1.3B flow-matching
backbone~\cite{wan2025}. The frozen video VAE encodes
the source video into latents $Z_s$, while the
pretrained text encoder extracts semantic features
from the lighting instruction.

\begin{figure*}[t]
    \centering
    \includegraphics[width=\textwidth]{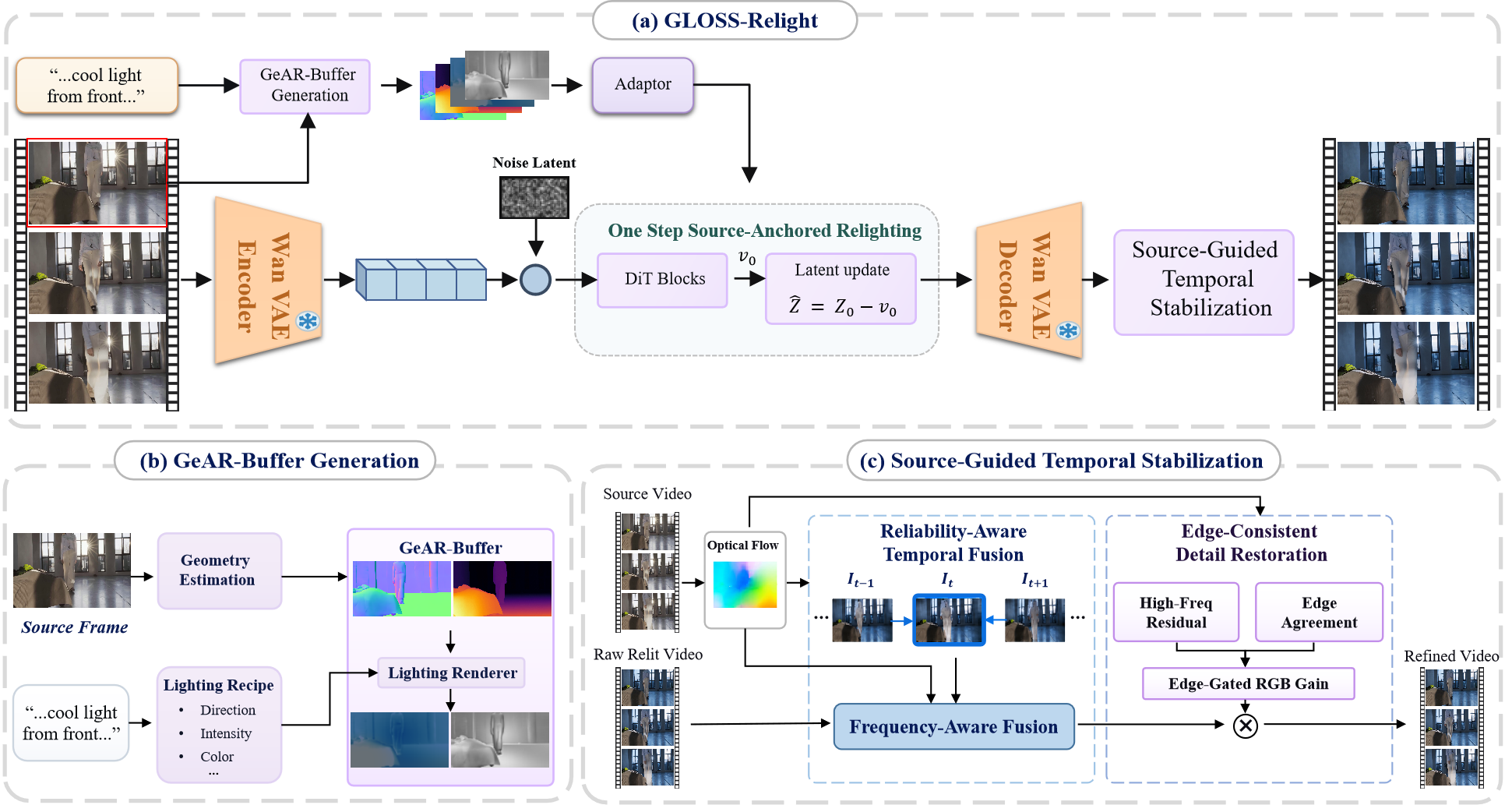}
\caption{\textbf{Overview of GLOSS-Relight.}
(a) An adapter conditions a single-step source latent update
on GeAR-Buffer features.
(b) The GeAR-Buffer combines first-frame geometry with lighting
cues rendered from a prompt-derived recipe.
(c) Source optical flow guides reliability-aware temporal fusion,
and an edge-gated RGB gain restores fine detail.}
    \label{fig:method}
\end{figure*}

As illustrated in Fig.~\ref{fig:method}, GLOSS-Relight
consists of three main components. First, we construct a Geometry-Anchored Relative Lighting Buffer
(GeAR-Buffer) by combining first-frame geometry
with text-specified lighting parameters to provide
spatial guidance for illumination changes
(Sec.~\ref{sec:gear}).
Next, we formulate relighting as a
source-anchored latent transformation,
where a GeAR-conditioned DiT predicts the
source-to-target latent displacement in a single
evaluation (Sec.~\ref{sec:onestep}).
Finally, the decoded video is refined through source-guided temporal fusion and detail
restoration, leveraging source-video motion
correspondences and high-resolution textures
(Sec.~\ref{sec:stabilization}).

\subsection{Dataset Construction}
\label{sec:dataset}

Collecting paired videos of the same scene under
different lighting is challenging.
We therefore adopt a keyframe-guided synthesis pipeline
that separates target lighting generation from video
propagation, as illustrated in Fig.~\ref{fig:dataset}(d).

Given an 81-frame source video $V_s$ and a lighting
instruction $p_k$, we first employ Seedream to generate
a relit keyframe, which is then propagated across the
source video using ID-V2V:
\begin{equation}
I_0^{(k)}=\mathcal S(I_0^s,p_k),\qquad
V^{(k)}=\mathcal P(V_s,I_0^{(k)}),
\end{equation}
where $\mathcal S$ and $\mathcal P$ denote the image
editing and video propagation models, respectively.

We generate multiple relighting variants using
directional and atmospheric lighting instructions,
as illustrated in Fig.~\ref{fig:dataset}(b).
The generated pairs undergo VLM-assisted screening
and human verification for lighting correctness
and structural consistency.
The resulting dataset contains 9,757 training pairs
across diverse human, animal, and landscape scenes
(Fig.~\ref{fig:dataset}(a,c)).

\subsection{Geometry-Anchored Lighting Conditioning}
\label{sec:gear}

We construct a Geometry-Anchored Relative Lighting Buffer
(GeAR-Buffer) to encode how the requested lighting changes
source illumination across surfaces. As shown in
Fig.~\ref{fig:method}(b), we estimate surface normals $N_0$
and relative depth $D_0$ from the first source frame using
Lotus~\cite{lotus} and map the lighting instruction $p$ to
a predefined recipe $\theta_\ell$ specifying the target light
direction, color, and intensity. Using the estimated geometry,
the lighting renderer evaluates ambient and point-light
responses to obtain a source-reference RGB illumination field
$E_s$ and a target field $E_\ell$. At each pixel $x$, we encode
the relative RGB modulation as
\begin{equation}
G_{\mathrm{RGB}}(x)
=
\frac{1}{4}\operatorname{clip}\!\left(
    \log\frac{E_\ell(x)}{E_s(x)}
    - \boldsymbol{\eta}m(x),\, -4,\, 4
\right),
\end{equation}
where the ratio, logarithm, and clipping operate channel-wise,
and $\boldsymbol{\eta}m(x)$ optionally corrects for localized
source illumination. Multiplicative shading factors shared by
$E_s$ and $E_\ell$ cancel in the ratio. To retain an explicit
directional cue, we compute a scalar surface response $S_\ell$
from the normal-dependent ambient and point-light terms under
$\theta_\ell$. The eight-channel GeAR-Buffer combines these
lighting cues with the first-frame geometry,
\begin{equation}
B_0
=
\operatorname{Concat}\!\left(
    N_0,\, 2D_0-1,\, G_{\mathrm{RGB}},\, S_\ell
\right)
\in \mathbb{R}^{H\times W\times 8}.
\end{equation}
During training, we fit lighting coefficients from paired
source--target observations. For text-guided inference, the
target coefficients are specified by $\theta_\ell$. The
supplementary material details the illumination parameterization.
To condition the DiT, a lightweight convolutional encoder maps
the resized buffer $B_0$ to a spatial anchor $A_0$, which the
adaptor injects via residual local cross-attention
(Fig.~\ref{fig:method}(a)). The anchor supplies shared keys
and values across latent time, and the video features supply
time-varying queries.

\subsection{Source-Anchored One-Step Video Relighting}
\label{sec:onestep}

A relit video shares its scene structure and motion with
the source. We exploit this correspondence by anchoring
the latent transformation at the source video and learning
a single update toward the relit latent.

\paragraph{Source-Anchored Training.}
Let $Z_s$ and $Z_{\mathrm{tar}}$ denote the VAE latents of
the source and target videos, respectively. During training,
we perturb $Z_s$ with temporally correlated noise
$\epsilon_{\mathrm{corr}}$ to obtain the source endpoint
$Z_{\mathrm{end}} = Z_s + \epsilon_{\mathrm{corr}}$.
We define a linear path and its associated velocity as
\begin{equation}
\begin{aligned}
Z_\sigma &= (1-\sigma) Z_{\mathrm{tar}}
             + \sigma Z_{\mathrm{end}},
             \qquad \sigma \in [0,1], \\
v^\star &= \frac{\mathrm{d}Z_\sigma}{\mathrm{d}\sigma}
           = Z_{\mathrm{end}} - Z_{\mathrm{tar}}.
\end{aligned}
\end{equation}
We train the DiT $v_\theta$ at the source endpoint
$\sigma=1$ to predict $v^\star$ from $Z_{\mathrm{end}}$
under conditioning $c$, which includes the text instruction
and the geometry-anchored lighting features
(Sec.~\ref{sec:gear}).

\paragraph{One-Step Inference.}
At inference, we start from the clean source latent $Z_s$
at $\sigma=1$ and take a single reverse step using one DiT
evaluation. The frozen VAE decoder then produces the raw
relit video for temporal stabilization.
\begin{equation}
\begin{aligned}
\hat{Z}_{\mathrm{tar}} &= Z_s - v_\theta(Z_s,1;c), \\
\hat{V}_{\mathrm{raw}} &=
    \mathcal{D}_{\mathrm{VAE}}(\hat{Z}_{\mathrm{tar}}).
\end{aligned}
\end{equation}

\begin{figure*}[t]
    \centering
    \includegraphics[width=\textwidth]{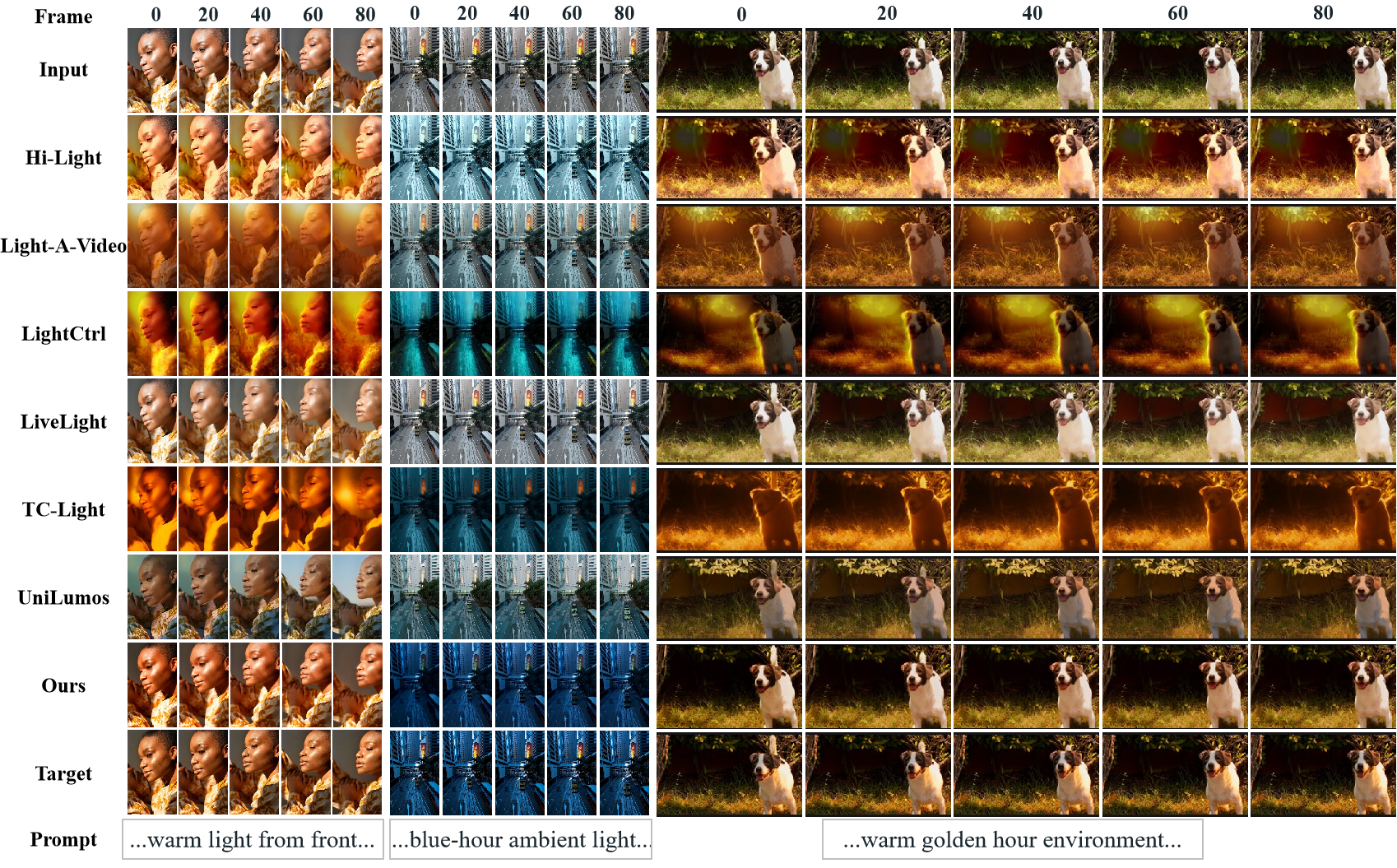}
    \caption{Qualitative comparison with state-of-the-art methods under directional and atmospheric lighting. Representative frames illustrate illumination changes, local shading, and preservation of scene appearance and structural details under object and camera motion.}
    \label{fig:qualitative_comparison}
\end{figure*}

\subsection{Source-Guided Temporal Stabilization}
\label{sec:stabilization}

We refine the raw relit video using temporal correspondences
from the source video to suppress residual flicker and
high-resolution source luminance to restore fine detail.

\paragraph{Reliability-Aware Temporal Fusion.}
Let $R_t$ and $S_t$ denote the raw relit frame and its
source counterpart at the generation resolution.
For each adjacent frame $j$, we estimate bidirectional
flow on the source and use $\mathcal W_{j\to t}$ to warp
frame $j$ to frame $t$. We compute a pixel-wise
reliability weight
\begin{equation}
\begin{aligned}
e^{\mathrm{fb}}_{tj}
&= \bigl\| f_{t\to j}
    + \mathcal W_{j\to t}(f_{j\to t}) \bigr\|,\\
e^{\mathrm{rgb}}_{tj}
&= \bigl\| S_t-\mathcal W_{j\to t}(S_j) \bigr\|,\\
w_{tj} &= \rho(e^{\mathrm{fb}}_{tj},e^{\mathrm{rgb}}_{tj}),
\end{aligned}
\end{equation}
where $\rho$ downweights correspondences with large
flow cycle or source photometric errors.

We decompose $R_t$ into a low-frequency RGB component
$X_{t,L}^{(0)}=\mathcal L(R_t)$ and a high-frequency
residual $X_{t,H}^{(0)}=R_t-X_{t,L}^{(0)}$, where
$\mathcal L$ is a spatial low-pass filter. For each band
$b\in\{L,H\}$, we fuse the aligned neighbors using a
bounded update anchored to the raw prediction:
\begin{equation}
\begin{aligned}
X_{t,b}^{(k+1)} &= X_{t,b}^{(0)}
                 + \mathcal C_b\!\left(\Delta_{t,b}^{(k)}\right),\\
\Delta_{t,b}^{(k)} &=
\mathcal F_b\!\left(
X_{t,b}^{(0)},
\left\lbrace\left(w_{tj},
\mathcal W_{j\to t}(X_{j,b}^{(k)})\right)\right\rbrace_{j\in\mathcal N_t}
\right),
\end{aligned}
\end{equation}
where $\mathcal N_t$ contains the adjacent frames,
$\mathcal F_b$ computes the reliability-weighted
correction, and $\mathcal C_b$ limits its magnitude.
We use more passes for the low-frequency band
($K_L>K_H$) to suppress illumination fluctuations
while limiting smoothing of fine structures. The
stabilized frame is
$\tilde I_t=X_{t,L}^{(K_L)}+X_{t,H}^{(K_H)}$.

\paragraph{Edge-Consistent Detail Restoration.}
Let $\ell_t^s$ denote the log-luminance of the
high-resolution source frame. We extract detail beyond
the generation resolution as
\begin{equation}
d_t = \ell_t^s -
\operatorname{Up}\!\left(\operatorname{Down}(\ell_t^s)\right).
\end{equation}
We weight $d_t$ by the agreement in edge orientation and
strength between the source and the upsampled stabilized
prediction, with reduced weights in dark or near-saturated
regions. We then align and fuse the gated residuals along
source flow and remove their low-frequency component to
obtain $\hat d_t$. The final RGB frame is
\begin{equation}
I_t^* = \operatorname{clip}\!\left(
    \operatorname{Up}(\tilde I_t)
    \odot \exp(\alpha\hat d_t),\,0,\,1
\right),
\end{equation}
where $\alpha$ controls the restoration strength and
the same gain is applied to all three RGB channels.

%% file: sec/4_Experiments.tex
\section{Experiments}
\label{sec:Experiments}

\subsection{Experiment Setting
}

\begin{table*}[t]
\centering
\caption{Quantitative comparison with state-of-the-art video relighting
methods on Paired Relighting Benchmark. Best and second-best results are
shown in bold and underlined, respectively.}
\label{tab:quantitative_comparison}
{\small
\setlength{\tabcolsep}{4pt}
\begin{tabular*}{\textwidth}{@{\extracolsep{\fill}}lccccccc@{}}
\toprule
& \multicolumn{3}{c}{\textbf{(a) Reference Fidelity}}
& \multicolumn{1}{c}{\textbf{(b) Temporal Consistency}}
& \multicolumn{2}{c}{\textbf{(c) Lumos Consistency}}
& \multicolumn{1}{c}{\textbf{(d) Visual Quality}} \\
\cmidrule(lr){2-4}\cmidrule(lr){5-5}\cmidrule(lr){6-7}\cmidrule(lr){8-8}
\textbf{Method}
& PSNR $\uparrow$
& SSIM $\uparrow$
& LPIPS $\downarrow$
& R-Motion $\downarrow$
& Avg. Score $\uparrow$
& Dense $\mathrm{L}_2$ Error $\downarrow$
& Aesthetic Quality $\uparrow$ \\
\midrule
Hi-Light      & 13.5846 & \underline{0.6537} & 0.3677 & 0.7308 & 0.8539 & 0.0371 & 0.5283 \\
Light-A-Video & 14.1010 & 0.6241 & 0.3887 & 0.6405 & 0.8156 & 0.0370 & \underline{0.5549} \\
LightCtrl     & 11.9678 & 0.4489 & 0.5747 & 2.1007 & 0.7667 & 0.0969 & 0.5047 \\
UniLumos      & 14.3915 & 0.5179 & 0.3938 & 0.5982 & \underline{0.8744} & 0.0341 & 0.5211 \\
TC-Light      & 12.7793 & 0.4845 & 0.5145 & \textbf{0.4279} & 0.7633 & 0.0541 & 0.5389 \\
LiveLight     & \underline{14.8986} & 0.5890 & \underline{0.3535} & 0.5599 & 0.8083 & \underline{0.0259} & 0.5221 \\
\midrule
\textbf{Ours}
& \textbf{20.8549}
& \textbf{0.7946}
& \textbf{0.1870}
& \underline{0.5233}
& \textbf{0.8783}
& \textbf{0.0182}
& \textbf{0.5629} \\
\bottomrule
\end{tabular*}
}
\end{table*}

\paragraph{Implementation Details.}

We use Wan2.1-T2V-1.3B as the backbone and freeze its VAE
and text encoder. We apply rank-128 LoRA~\cite{lora}
($\alpha=128$) to the attention and FFN projections in all
30 DiT blocks and train the conditioning modules directly.
We use AdamW~\cite{adamw} with a weight decay of $0.01$ and
learning rates of $10^{-5}$ for LoRA and source conditioning,
$5\times10^{-5}$ for the spatial adapter, and $2\times10^{-5}$
for exposure conditioning. We train for 10,000 steps on
four H100 GPUs with a batch size of 4, using 200 warmup
steps followed by cosine decay. Training progresses from
17- to 49- to 81-frame clips.

\paragraph{Datasets and Benchmarks.}
We train on 9,757 source--target video pairs
(Fig.~\ref{fig:dataset}). The \textbf{Paired Relighting
Benchmark} contains 300 held-out cases with generated
relighting references for quantitative evaluation.
In this setting, we condition GLOSS-Relight on a lighting
recipe fitted to the first frame of each reference video.
The \textbf{Real-World Relighting Benchmark} contains 120
unpaired DAVIS cases~\cite{davis}. We assess text-guided
control of lighting direction and atmosphere by varying
one lighting attribute at a time for the same source clip.

\paragraph{Evaluation Metrics.}
We evaluate the 300 paired cases along four dimensions.
\textit{(a) Reference fidelity.}
We compute PSNR, SSIM, and LPIPS~\cite{lpips} between
corresponding relit and reference frames, averaging first
over frames within each clip and then over clips.
\textit{(b) Temporal consistency.}
We report R-Motion~\cite{unilumos}, a temporal smoothness
metric derived from VBench~\cite{vbench}.
\textit{(c) Lumos consistency.}
The Lumos Avg.\ Score measures agreement between six
lighting attributes predicted by Qwen2.5-VL~\cite{qwen25vl}
and the reference annotations. Dense $\mathrm{L}_2$ Error
quantifies discrepancies between the depth and surface
normal maps estimated by Lotus~\cite{lotus} for the relit
and reference videos.
\textit{(d) Visual quality.}
We use VBench's Aesthetic Quality~\cite{vbench},
which averages frame-level scores from the LAION aesthetic
predictor.

\subsection{Comparison with State-of-the-Art Methods}
We compare GLOSS-Relight with six video relighting methods
on 300 held-out cases from the Paired Relighting Benchmark.
The training-free baselines include Hi-Light~\cite{hi_light},
Light-A-Video~\cite{light_a_video}, LightCtrl~\cite{lightctrl},
and TC-Light~\cite{tc_light}. Among these methods, TC-Light
combines training-free relighting with per-video optimization
at inference. The training-based baselines are
UniLumos~\cite{unilumos} and LiveLight~\cite{livelight}.
For this paired evaluation, GLOSS-Relight uses a lighting
recipe fitted to the first frame of each reference video.

\begin{figure*}[t]
    \centering
    \includegraphics[width=\textwidth]{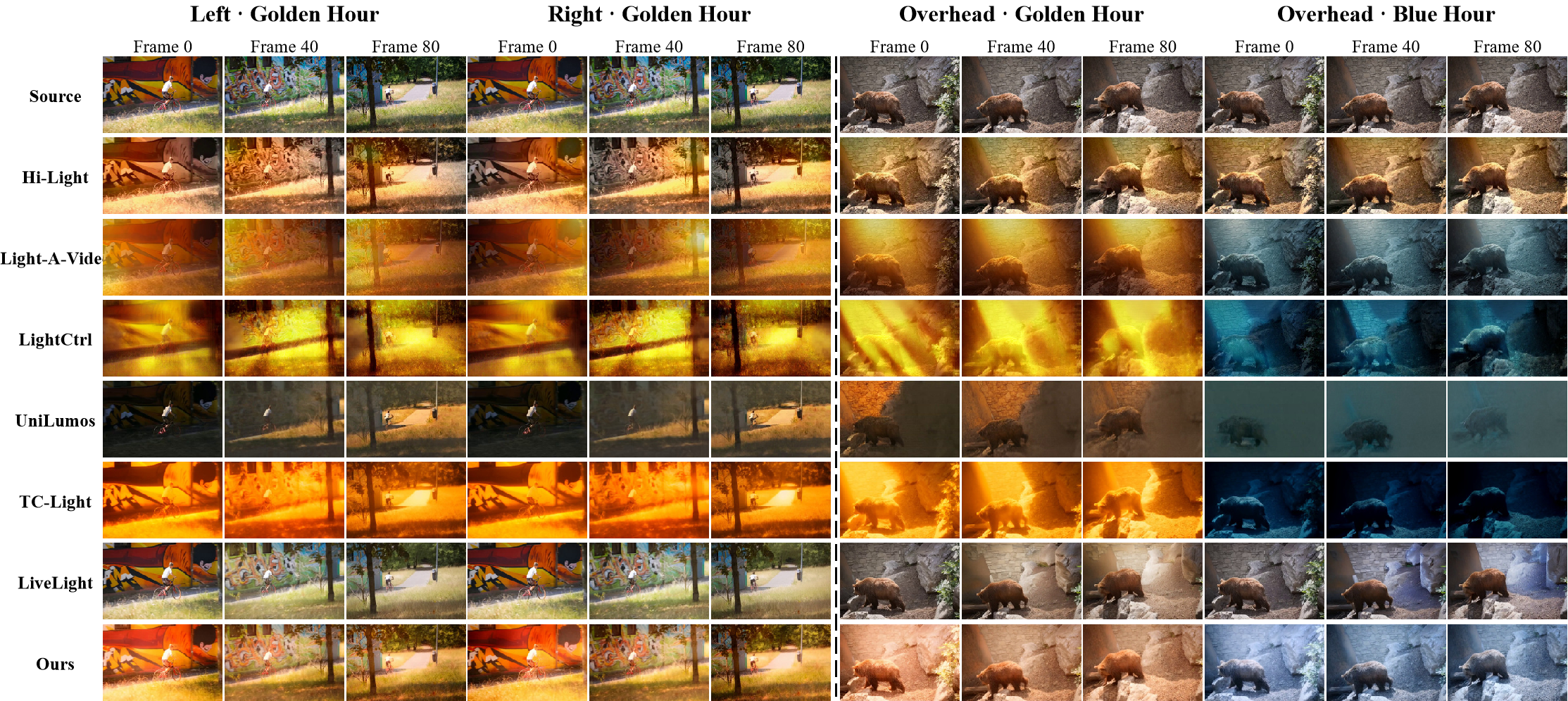}
\caption{\textbf{Lighting controllability on DAVIS.}
Varying direction at golden hour (left) and atmosphere under
fixed overhead lighting (right).}
    \label{fig:control}
\end{figure*}

\paragraph{Quantitative Comparison.}
Under the reference-fitted lighting protocol, GLOSS-Relight
improves most clearly in reference fidelity
(Tab.~\ref{tab:quantitative_comparison}). Compared with
LiveLight, the strongest baseline on PSNR, LPIPS, and Dense
$\mathrm{L}_2$ Error, it gains 5.96~dB in PSNR and reduces
LPIPS and Dense $\mathrm{L}_2$ Error by 47.1\% and 29.7\%,
respectively. These gains indicate closer agreement with
the reference appearance and estimated geometry. GLOSS-Relight
also leads on Lumos Avg.\ Score and Aesthetic Quality by
smaller margins. It ranks second on R-Motion (0.5233),
behind TC-Light (0.4279), which uses per-video optimization.

\paragraph{Qualitative Comparisons.}
Figure~\ref{fig:qualitative_comparison} compares five sampled
frames per sequence. In the portrait, GLOSS-Relight reproduces
the reference's warm frontal highlights and retains facial
detail as the subject turns. Light-A-Video casts warm light
across a broader region. In the urban scene, GLOSS-Relight
matches the reference's deep blue-hour tone with street and
facade details still visible. LightCtrl produces a stronger
cyan cast. In the animal scene, GLOSS-Relight warms the grass
and keeps the dog's coat markings visible. TC-Light emphasizes
rim lighting and leaves much of the coat in shadow.

\begin{table}[t]
    \centering
    \caption{Ablation of geometry-aware lighting conditioning with temporal adaptation (GeAR) and source-guided temporal stabilization (SS) on the Paired Relighting Benchmark.}
    \label{tab:ablation}
    \footnotesize
    \setlength{\tabcolsep}{2pt}
    \renewcommand{\arraystretch}{1.12}
    \begin{tabular*}{\columnwidth}{@{\extracolsep{\fill}}*{6}{c}@{}}
        \toprule
        \textbf{GeAR}
        & \textbf{SS}
        & \textbf{PSNR}\,$\uparrow$
        & \textbf{SSIM}\,$\uparrow$
        & \textbf{LPIPS}\,$\downarrow$
        & \textbf{R-Motion}\,$\downarrow$ \\
        \midrule
        -- & --
        & 17.9680 & 0.7225 & 0.2506 & 0.6930 \\
        $\checkmark$ & --
        & 20.8151 & 0.7880 & 0.1864 & 0.7227 \\
        $\checkmark$ & $\checkmark$
        & \textbf{20.8549} & \textbf{0.7946} & \textbf{0.1870} & \textbf{0.5233} \\
        \bottomrule
    \end{tabular*}
\end{table}

\begin{table}[t]
    \centering
    \caption{GeAR-Buffer input ablation.}
    \label{tab:gear_ablation}
    \footnotesize
    \setlength{\tabcolsep}{2pt}
    \renewcommand{\arraystretch}{1.12}
    \begin{tabular*}{\columnwidth}{@{\extracolsep{\fill}}*{6}{c}@{}}
        \toprule
        \multicolumn{3}{c}{\textbf{GeAR-Buffer Inputs}}
        & \multicolumn{3}{c}{\textbf{Metrics}} \\
        \cmidrule(lr){1-3}\cmidrule(lr){4-6}
        $N_0,D_0$
        & $G_{\mathrm{RGB}}$
        & $S_\ell$
        & \textbf{PSNR}\,$\uparrow$
        & \textbf{SSIM}\,$\uparrow$
        & \textbf{LPIPS}\,$\downarrow$ \\
        \midrule
        -- & -- & --
        & 17.9680 & 0.7225 & 0.2506 \\
        $\checkmark$ & -- & --
        & 18.2974 & 0.7427 & 0.2124 \\
        $\checkmark$ & $\checkmark$ & --
        & \textbf{20.8152} & 0.7879 & 0.1873 \\
        $\checkmark$ & $\checkmark$ & $\checkmark$
        & 20.8151 & \textbf{0.7880} & \textbf{0.1864} \\
        \bottomrule
    \end{tabular*}
\end{table}

\subsection{Ablation Study}

\paragraph{Pipeline Components.}
Table~\ref{tab:ablation} shows that GeAR improves reference
fidelity, raising PSNR by 2.85~dB and reducing LPIPS from
0.2506 to 0.1864. With GeAR fixed, adding source-guided
temporal stabilization reduces R-Motion by 27.6\% (from
0.7227 to 0.5233) and raises SSIM from 0.7880 to 0.7946.
The improvement in temporal consistency comes with a small
increase in LPIPS to 0.1870.

\paragraph{GeAR-Buffer Inputs.}
Table~\ref{tab:gear_ablation} shows that conditioning on
first-frame normals and depth improves PSNR by 0.33~dB
over the baseline. Adding reference-fitted RGB modulation
yields a further 2.52~dB gain and reduces LPIPS from 0.2124
to 0.1873, accounting for most of the PSNR improvement in
this ablation. Adding the directional response and temporal
adapter together yields marginal improvements in SSIM and
LPIPS, with nearly identical PSNR.

\subsection{Lighting Controllability and Generalization}

We evaluate text-guided relighting on 120 unpaired DAVIS
cases. Figure~\ref{fig:control} illustrates how GLOSS-Relight
responds to changes in one lighting attribute at a time.
In the cyclist sequence, switching the light from left to
right redistributes brightness across the mural and grass
while preserving the golden-hour palette. In the bear
sequence, switching from golden hour to blue hour under
fixed overhead lighting shifts the scene from amber to
blue while retaining fur and rock detail. LiveLight shows a weaker directional response, and Hi-Light retains a warm cast under blue-hour prompting.

\subsection{User Study}
Our study involved 11 participants and covered 1,600
evaluation cases. Participants rated the overall visual
quality of relit videos on a five-point scale.
GLOSS-Relight achieves the highest mean opinion score (Fig.~\ref{fig:overall}(b)).

\subsection{Inference Efficiency}
We measure model inference latency per 81-frame clip
(Fig.~\ref{fig:overall}(c)). GLOSS-Relight predicts a
source-anchored latent update with a single DiT evaluation
and achieves the lowest latency among the evaluated methods
at $23.14 \pm 0.16$~s per clip. The fastest baseline,
UniLumos-1.3B, takes $66.01 \pm 0.19$~s per clip, yielding
a $2.85\times$ model inference speedup for GLOSS-Relight.


%% file: sec/5_discussion.tex
\section{Conclusion}
\label{sec:Discussion}

We presented GLOSS-Relight, which uses first-frame geometry
to guide source-anchored relighting in one denoising step
and source-guided stabilization to reduce flicker and restore
fine detail. Trained on 9,757 video pairs, GLOSS-Relight leads in PSNR and
LPIPS on 300 paired cases with reference-fitted lighting and
demonstrates text-guided control of lighting direction and
atmosphere on 120 unpaired DAVIS cases. It earns the highest
mean visual quality rating and achieves a $2.85\times$ model
inference speedup over the fastest baseline on 81-frame clips.

%% file: sec/X_suppl.tex
\clearpage
\makeatletter
\global\Hy@pagecounter=\numexpr\value{page}-1\relax
\makeatother
\hypersetup{hypertexnames=false}
\setcounter{page}{1}
\makeatletter
\patchcmd{\maketitlesupplementary}
  {\vspace{1.0em}}
  {\vspace{1.0em}
   {\includegraphics[width=\textwidth]{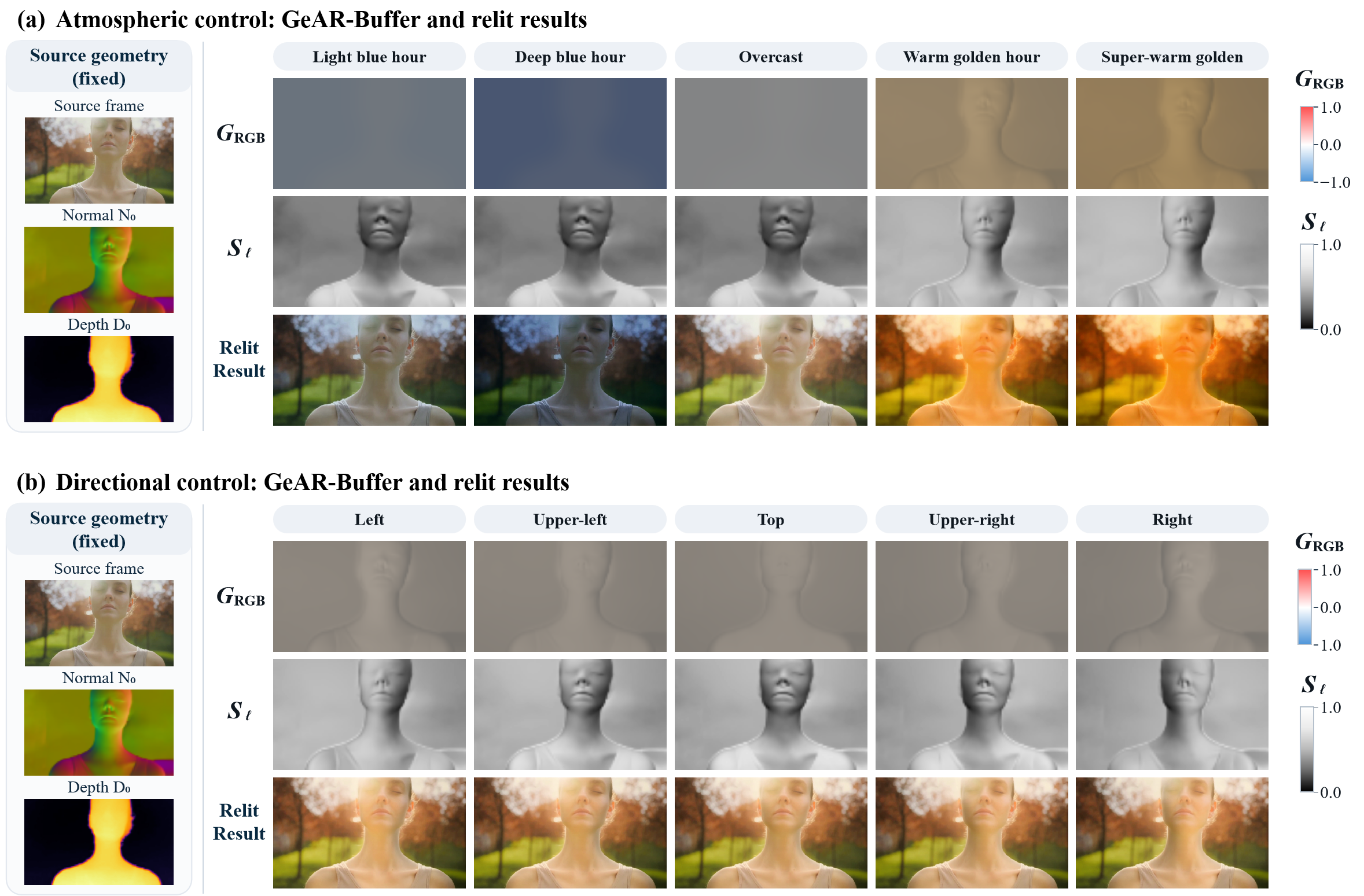}}
   \captionsetup{hypcap=false}
   \captionof{figure}{Visualization of GeAR-Buffer under controlled lighting.
   (a) Atmospheric control with five lighting presets.
   (b) Directional control with varying virtual light positions.
   The source frame and estimated geometry remain fixed,
   while the RGB modulation $G_{\mathrm{RGB}}$ and directional
   response $S_\ell$ encode the prescribed lighting changes,
   producing corresponding relit results.}\label{fig:sup_control}\par\vspace{0.5em}}
  {}{\PackageError{supplementary}{Could not place Figure 6 on the first page}{}}
\makeatother
\maketitlesupplementary{}

\section{GeAR-Buffer Construction and Implementation}\label{sec:supp_gear}

\paragraph{Geometry-Aware Illumination Proxies.}
Given first-frame unit normals $N_0$ and relative nearness
$D_0\in[0,1]$, we approximate ambient illumination using
three fixed directions $\mathbf d_k$, obtained by normalizing
$(-0.7,-1,-0.45)$, $(0.7,-1,-0.45)$, and $(0,-0.65,-1)$.
The ambient response and depth-dependent weighting are
\begin{align}
s_a(x) &= \frac{1}{3}\sum_{k=1}^{3}
    \operatorname{clip}({N_0(x)}^\top\mathbf d_k,0,1),\\
b(x) &= 0.5+s_a(x),\\
r(x) &= \mathcal G_5\!\left[
    \operatorname{clip}\!\left(
    \frac{D_0(x)-0.25}{0.5},0,1
    \right)\right],
\end{align}
where $\mathcal G_\sigma$ denotes Gaussian smoothing.
We smooth $D_0$ with a $5\times5$ mean filter and back-project
it to proxy coordinates $P(x)$ using a $55^\circ$ field of
view and $z(x)=0.35+1.65(1-\overline D_0(x))$.
For a virtual point light at $\mathbf p_\ell$, we compute
\begin{align}
d_\ell(x) &= \max(\|\mathbf p_\ell-P(x)\|_2,10^{-4}),\\
s_p(x) &= \operatorname{clip}\!\left(
    {N_0(x)}^\top
    \frac{\mathbf p_\ell-P(x)}{d_\ell(x)},0,1
    \right),\\
u(x) &= \frac{s_p(x)}{1+0.65{d_\ell(x)}^2}.
\end{align}
We assume unit visibility and set $s_p=u=0$ when no
point light is specified.

The source-reference and target RGB illumination fields are
\begin{align}
E_s(x) &= 0.19b(x)+\boldsymbol{\gamma}_s u(x),\\
E_\ell^{\mathrm{amb}}(x)
&=b(x)\max\!\left(
0.19\exp[\mathbf a+\mathbf q r(x)],0.01
\right),\\
E_\ell(x) &= E_\ell^{\mathrm{amb}}(x)
+\boldsymbol{\gamma}_\ell u(x),
\end{align}
where $\mathbf a$ and $\mathbf q$ control global and
depth-dependent ambient modulation, and
$\boldsymbol{\gamma}_s,\boldsymbol{\gamma}_\ell$ denote
source and target RGB point-light coefficients.
All RGB operations are channel-wise. The rendered
RGB modulation is defined as
\begin{equation}
G_{\mathrm{RGB}}^{\mathrm{render}}(x)
=\frac14\operatorname{clip}\!\left(
\log\frac{E_\ell(x)}{E_s(x)}
-\boldsymbol{\eta}m_0(x),-4,4
\right),
\end{equation}
where $m_0$ is an optional soft highlight mask and
$\boldsymbol{\eta}$ controls channel-wise attenuation.
The directional response is
\begin{equation}
S_\ell(x)=
\frac{w_a(x)s_a(x)+w_p(x)s_p(x)}
{\max(w_a(x)+w_p(x),10^{-8})},
\end{equation}
where $w_a$ and $w_p$ are the RGB means of
$E_\ell^{\mathrm{amb}}$ and
$\boldsymbol{\gamma}_\ell u$, respectively.
These fields serve as geometry-aware lighting proxies
rather than physically calibrated irradiance estimates.

\paragraph{Lighting Recipes and Conditioning Modes.}
Given a structured lighting recipe, we initialize
\begin{align}
\mathbf a &=
\operatorname{clip}\!\left(
\log\frac{\mathbf c_{\mathrm{amb}}+0.01}{0.19},-4,4
\right),\\
\boldsymbol{\gamma}_\ell
&=\mathrm{intensity}\cdot\mathrm{lightRGB},\\
\mathbf q&=\boldsymbol{\gamma}_s
=\boldsymbol{\eta}=\mathbf 0.
\end{align}
The recipe may override these defaults. For multi-light
metadata, we select the light with the highest intensity
times summed RGB components and approximate directional
lights by virtual point lights at
$1.25\mathbf d/\|\mathbf d\|_2$.

\begin{figure*}[!t]
    \centering
    \includegraphics[width=\textwidth]{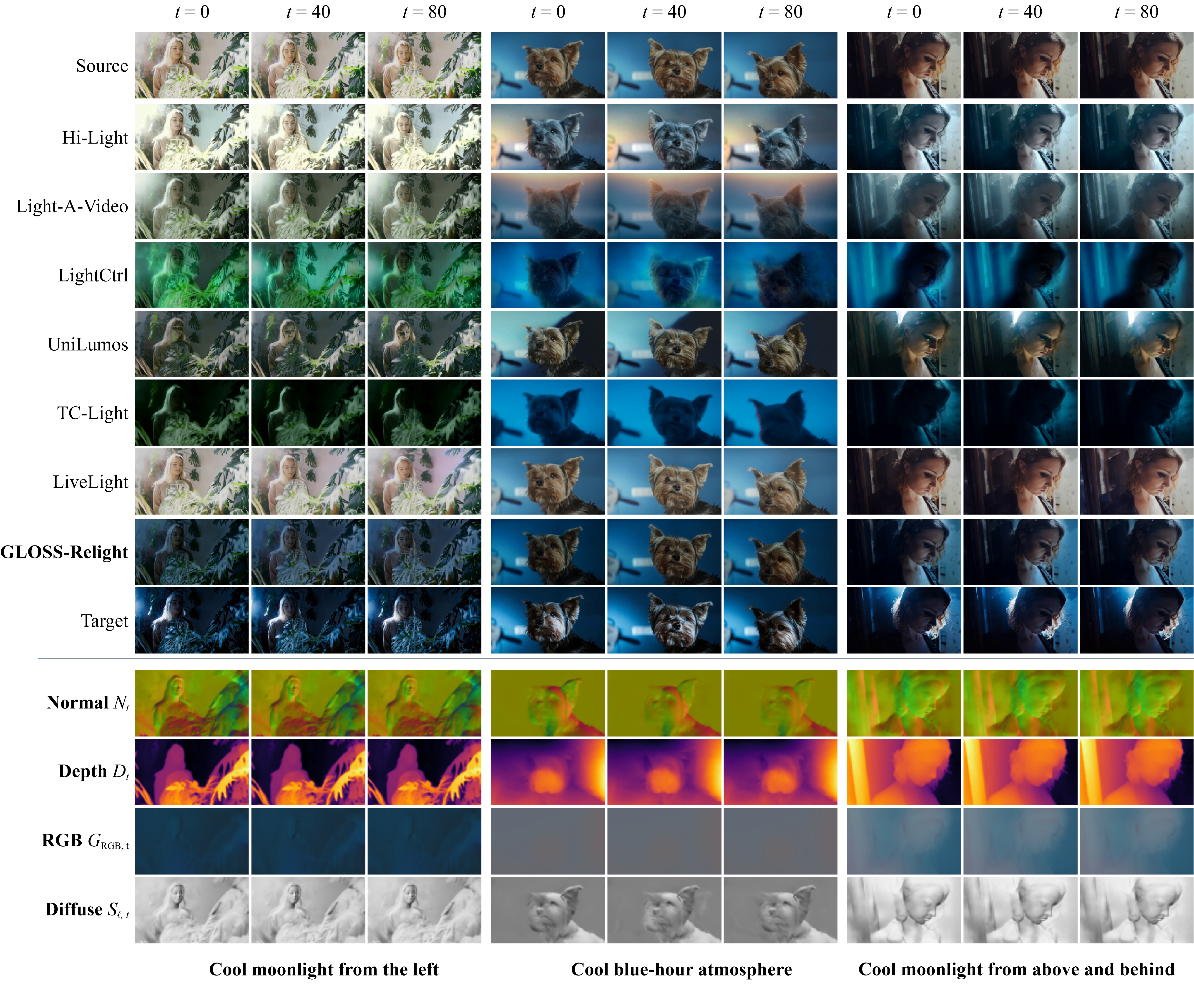}
    \caption{Additional comparisons on three held-out paired videos.
    Frames at $t=0,40,80$ are shown alongside frame-wise
    visualizations of geometry ($N_t,D_t$) and lighting cues
    ($G_{\mathrm{RGB},t},S_{\ell,t}$).}
    \label{fig:supp_paired_comparisons}
\end{figure*}

\begin{figure*}[!t]
    \centering
    \includegraphics[width=\textwidth]{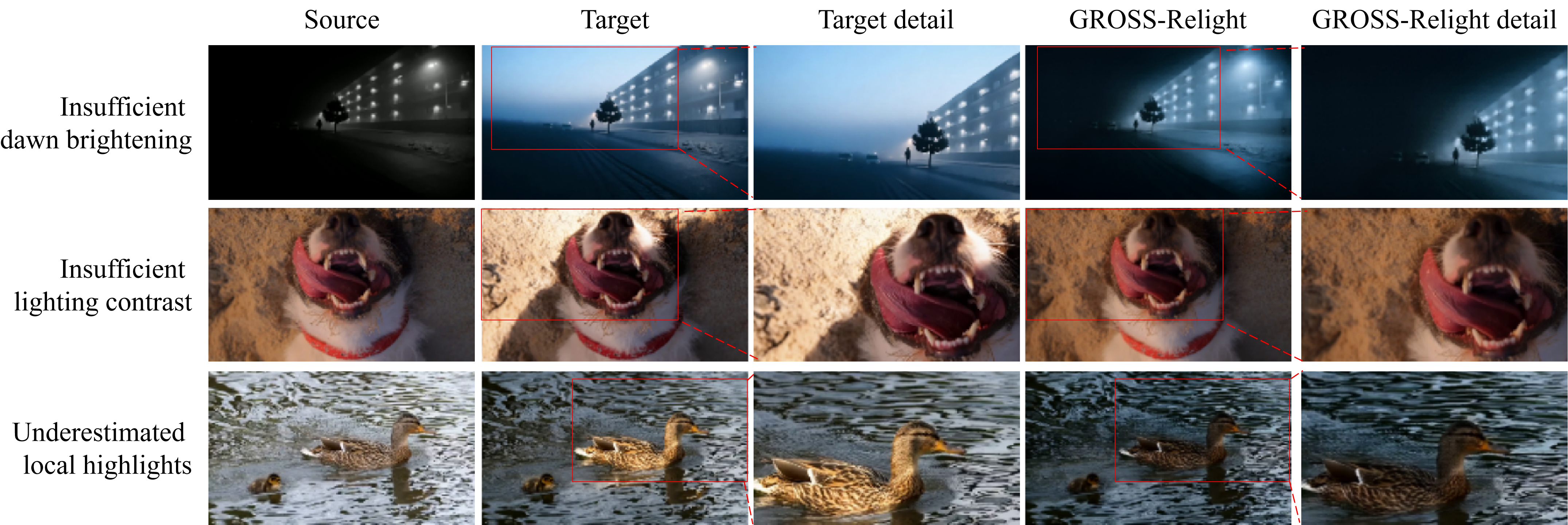}
    \caption{Representative failure cases of GLOSS-Relight.
    From top to bottom: incomplete dawn illumination recovery,
    weakened cast-shadow contrast, and insufficient localized
    highlights. Zoomed-in regions highlight discrepancies
    between the target reference and our results.}
    \label{fig:failcase}
\end{figure*}

\begin{figure*}[!t]
    \centering
    \includegraphics[width=\textwidth]{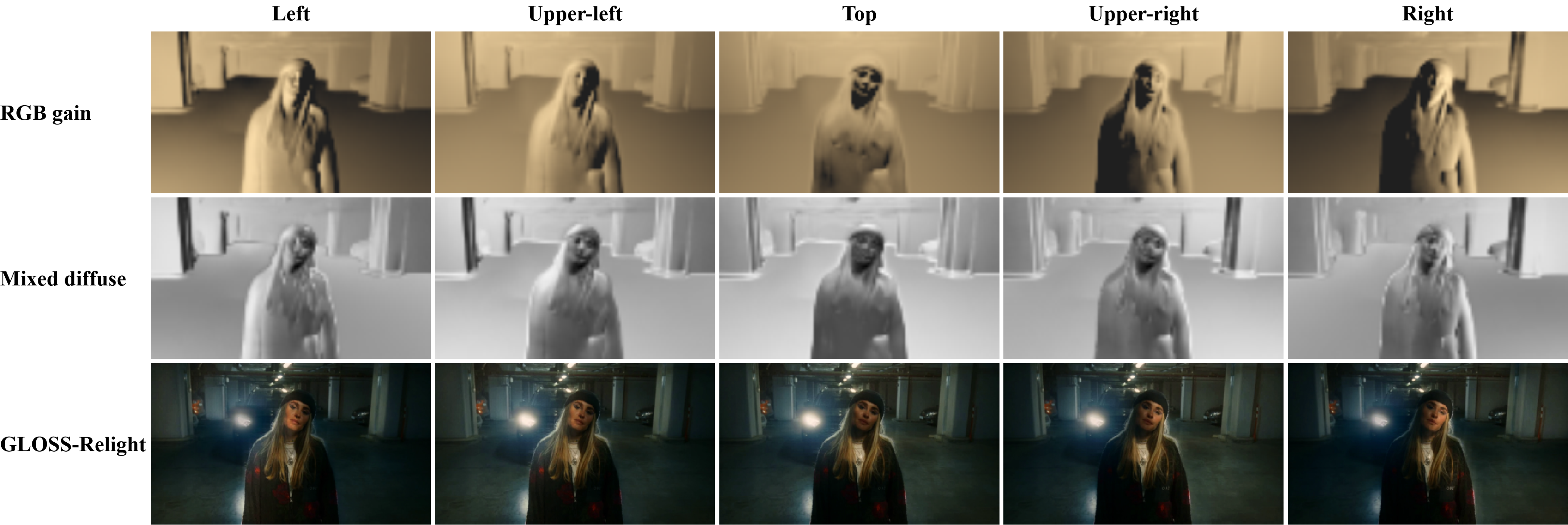}
    \caption{Directional lighting control with GeAR-Buffer.
    We visualize RGB modulation, diffuse response, and
    corresponding relit results under five virtual light
    directions, demonstrating controllable directional relighting.}
    \label{fig:supp_direction}
\end{figure*}


For reference-guided conditioning, we compute the
linear-RGB log difference between the first source
and reference frames:
\begin{equation}
\boldsymbol{\delta}(x)=
\log(I_t^{\mathrm{lin}}(x)+0.01)
-\log(I_s^{\mathrm{lin}}(x)+0.01).
\end{equation}
We use confidence weights $w$ to suppress dark, saturated,
and structurally inconsistent pixels. The observed RGB
modulation is
\begin{equation}
G_{\mathrm{RGB}}^{\mathrm{obs}}(x)=
\frac14\operatorname{clip}\!\left(
\frac{\mathcal G_{2.5}[\mathcal A(w\boldsymbol{\delta})]}
{\max(\mathcal G_{2.5}[\mathcal A(w)],10^{-6})},
-4,4
\right),
\end{equation}
where $\mathcal A$ denotes area resampling.
We fit the lighting coefficients using confidence-weighted
bounded least squares with a weak parameter prior,
a soft-$\ell_1$ loss ($f_{\mathrm{scale}}=0.15$),
and at most 60 function evaluations.
Log-gain parameters are bounded to $[-4,4]$, while
point-light and highlight attenuation coefficients are
bounded to $[0,4]$. Light positions remain fixed.

The final eight-channel GeAR-Buffer is
\begin{equation}
B_0=M_0\odot
\operatorname{Concat}
(N_0,2D_0-1,G_{\mathrm{RGB}},S_\ell),
\end{equation}
where $M_0$ denotes geometry validity and
\begin{equation}
G_{\mathrm{RGB}}=
\begin{cases}
G_{\mathrm{RGB}}^{\mathrm{obs}},
& \text{reference-guided},\\
G_{\mathrm{RGB}}^{\mathrm{render}},
& \text{text-guided}.
\end{cases}
\end{equation}
In the reference-guided setting, the observed RGB
modulation is combined with a directional response
rendered using the fitted lighting parameters. In the
text-guided setting, both lighting cues are constructed
from the specified recipe without reference images.

\paragraph{GeAR-Buffer Visualization.}
Figure~\ref{fig:sup_control} visualizes the RGB
modulation and directional response under varying
atmospheric presets and virtual light positions.
With fixed source geometry, the resulting changes
in GeAR-Buffer illustrate its ability to represent
different lighting configurations.

\section{Additional Qualitative Results}
\label{sec:supp_additional_qualitative}

\paragraph{Additional Comparisons on Paired Videos.}
Figure~\ref{fig:supp_paired_comparisons} presents additional
comparisons with six competing methods on three held-out
paired videos. GLOSS-Relight achieves closer agreement
with the reference illumination while preserving scene
content and subject appearance. In the foliage-rich
scene, our method reproduces the cool, low-key lighting,
whereas several baselines retain excessive brightness
or introduce noticeable color shifts. In the moving
dog sequence, it maintains the target blue-toned
appearance and facial details across different poses.
For the backlit portrait, GLOSS-Relight captures the
overall cool illumination while preserving facial
structure, although the reference's sharp rim lighting
is less pronounced.

To illustrate the underlying lighting representation,
we additionally visualize frame-wise surface normals
$N_t$, depth $D_t$, RGB modulation $G_{\mathrm{RGB},t}$,
and diffuse response $S_{\ell,t}$. These maps reveal
the spatial correspondence between scene geometry
and illumination cues. They are provided for
visualization only; the model conditions on a shared
first-frame GeAR-Buffer throughout the video.

\paragraph{Directional Lighting Control.}
Figure~\ref{fig:supp_direction} further examines
directional controllability by varying the virtual
light position while keeping the source video and
other lighting settings fixed. As the light moves
from left to right, the RGB modulation and diffuse
response exhibit distinct spatial variations,
reflecting the prescribed illumination direction.
The corresponding relit videos show direction-dependent
appearance changes while maintaining scene content.
These results illustrate how GeAR-Buffer translates
explicit lighting specifications into spatially
structured conditioning signals.

\paragraph{Limitations and Failure Cases.}
Figure~\ref{fig:failcase} presents three representative
failure cases that highlight the limitations of
GLOSS-Relight in handling complex illumination changes.
In the dawn scene, the method only partially recovers
the brighter target illumination, leaving distant
regions underexposed. In the dog sequence, cast-shadow
boundaries exhibit weaker contrast than the reference.
In the duck sequence, localized highlights remain
underrepresented despite the overall illumination
change. These cases indicate that, while GLOSS-Relight
effectively captures broad lighting variations,
large exposure transitions and fine-grained lighting
effects, particularly sharp shadows and localized
highlights, remain challenging.

\begin{table}[t]
    \centering
    \small
    \setlength{\tabcolsep}{4pt}
    \caption{
    Hyperparameters for source-guided temporal stabilization.
    Tol. denotes the fusion tolerance, and Cap limits
    deviations from the initial prediction in each component.
    }
    \label{tab:ss_hyperparameters}
    \begin{tabular}{lcccc}
        \toprule
        Component & Iter. & Strength & Tol. & Cap \\
        \midrule
        Low-frequency RGB
            & 6 & 2.50 & 0.090 & 0.10 \\
        High-frequency RGB
            & 2 & 0.70 & 0.045 & 0.04 \\
        Source detail
            & 2 & 0.95 & 0.070 & 0.09 \\
        \bottomrule
    \end{tabular}
\end{table}

\section{Source-Guided Temporal Stabilization.}
We estimate bidirectional optical flow between adjacent
source frames using pretrained RAFT-Large
(\texttt{C\_T\_SKHT\_V2}) with 12 iterations per direction.
Temporal RGB fusion uses Gaussian smoothing
($\sigma=1.4$) for frequency decomposition, followed
by separate low- and high-frequency refinement.
For source-guided detail restoration, edge agreement
is computed using $3\times3$ Sobel gradients, and the
restored details are applied through a shared RGB gain
with $\alpha=0.9$.
Temporal fusion operates at 480p, followed by detail
restoration at 720p. The refined videos are resized
to 480p for paired quantitative evaluation.
Table~\ref{tab:ss_hyperparameters} reports the
refinement hyperparameters.